\documentclass{article}

\usepackage{microtype}
\usepackage{graphicx}
\usepackage{subcaption}
\usepackage{booktabs} 
\usepackage[table]{xcolor}
\usepackage{hyperref}
\usepackage{tabularx}
\usepackage{array}

\usepackage[preprint]{icml2027}

\usepackage{amsmath}
\usepackage{amssymb}
\usepackage{mathtools}
\usepackage{amsthm}
\usepackage{multirow}
\usepackage{colortbl}
\usepackage{enumitem}
\usepackage{stfloats}

\theoremstyle{plain}

\theoremstyle{definition}

\theoremstyle{remark}

\definecolor{RowHighlight}{RGB}{236, 253, 245}
\definecolor{RowLoRA}{RGB}{245, 243, 255}
\definecolor{RowOracle}{RGB}{241, 245, 249}
\icmltitlerunning{OccReason-KITTI: A Benchmark for 3D Occlusion Reasoning}

\begin{document}

\twocolumn[
  \icmltitle{OccReason-KITTI: A Benchmark for 3D Occlusion Reasoning}

  \icmlsetsymbol{equal}{*}

  \begin{icmlauthorlist}
    \icmlauthor{Zhenyu Li}{anon}
  \end{icmlauthorlist}

  \icmlaffiliation{anon}{Qilu University of Technology (Shandong Academy of Sciences)}
  \icmlcorrespondingauthor{Zhenyu Li}{lizhenyu@qlu.edu.cn}

  \icmlkeywords{Autonomous Driving, 3D Semantic Scene Completion, Vision-Language Models, Uncertainty Quantification, Epistemic Blind Spots, ICML}

]

\printAffiliationsAndNotice{}  

\begin{abstract}
Autonomous-driving vision-language models (VLMs) increasingly answer 3D spatial queries, yet current benchmarks suffer from three conflated assumptions: treating absent sensor returns behind occluders as empty space, overlooking geometric or textual shortcuts, and merging occluded-zone hazard risk ($U_{\text{env}}$) with model predictive error ($U_{\text{model}}$). Auditing 36,134 SemanticKITTI queries, we build \textbf{\textsc{OccReason-KITTI-Clean}} (25,765 QA pairs) using strictly single-scan visible anchors, chance-level text gates, and coordinate-matched occluded-hazard (\texttt{ENV}) tests where geometric rules stall near chance. We propose \textbf{Dual-Head \textsc{QG-3DGC}}, uniting query-guided 3D frustum completion, differentiable Beer-Lambert attenuation, metric context-halo RoI pooling, stop-gradient $(U_{\text{env}}, U_{\text{model}})$ heads, and a 36-token \texttt{Qwen2.5-VL-7B} LoRA bridge. Evaluated across both official Val~08 and a strictly zero-leakage unseen-sequence blind test (Train~00--07, Val~08, Test~09+10; Stage~1 from scratch), pure-3D \textsc{QG-3DGC} dominates occluded hazard risk (\textbf{72.05\%} Val / \textbf{73.02\%} Blind AUROC, $4.6\times$ lower ECE, \textbf{2.66--3.03\,m} MAE), while on unseen routes 3D-RoI LoRA surpasses \texttt{RGB-Only LoRA} overall (54.14\% vs.\ 51.23\%, winning Core-5 at \textbf{54.96\%}) with \textbf{0.093} ECE. Our code and benchmark are available at \textcolor{blue}{https://github.com/CV4RA/OccReason-KITTI.}
\end{abstract}

\section{Introduction}
\label{sec:intro}
Multimodal large language models (MLLMs) now describe traffic scenes and propose driving maneuvers with impressive fluency \citep{qian2024nuscenesqa,sima2024drivelm,marcu2024lingoqa,wang2025omnidrive, li2025place}. Yet rising benchmark scores obscure a foundational scientific question: \emph{when a driving assistant answers a cluttered 3D spatial query, is it reading visible surfaces, reconstructing physically occluded 3D geometry, exploiting geometric-rule shortcuts, or hallucinating inside unobserved blind spots?}

\begin{figure*}
    \centering
    \includegraphics[width=0.76\textwidth]{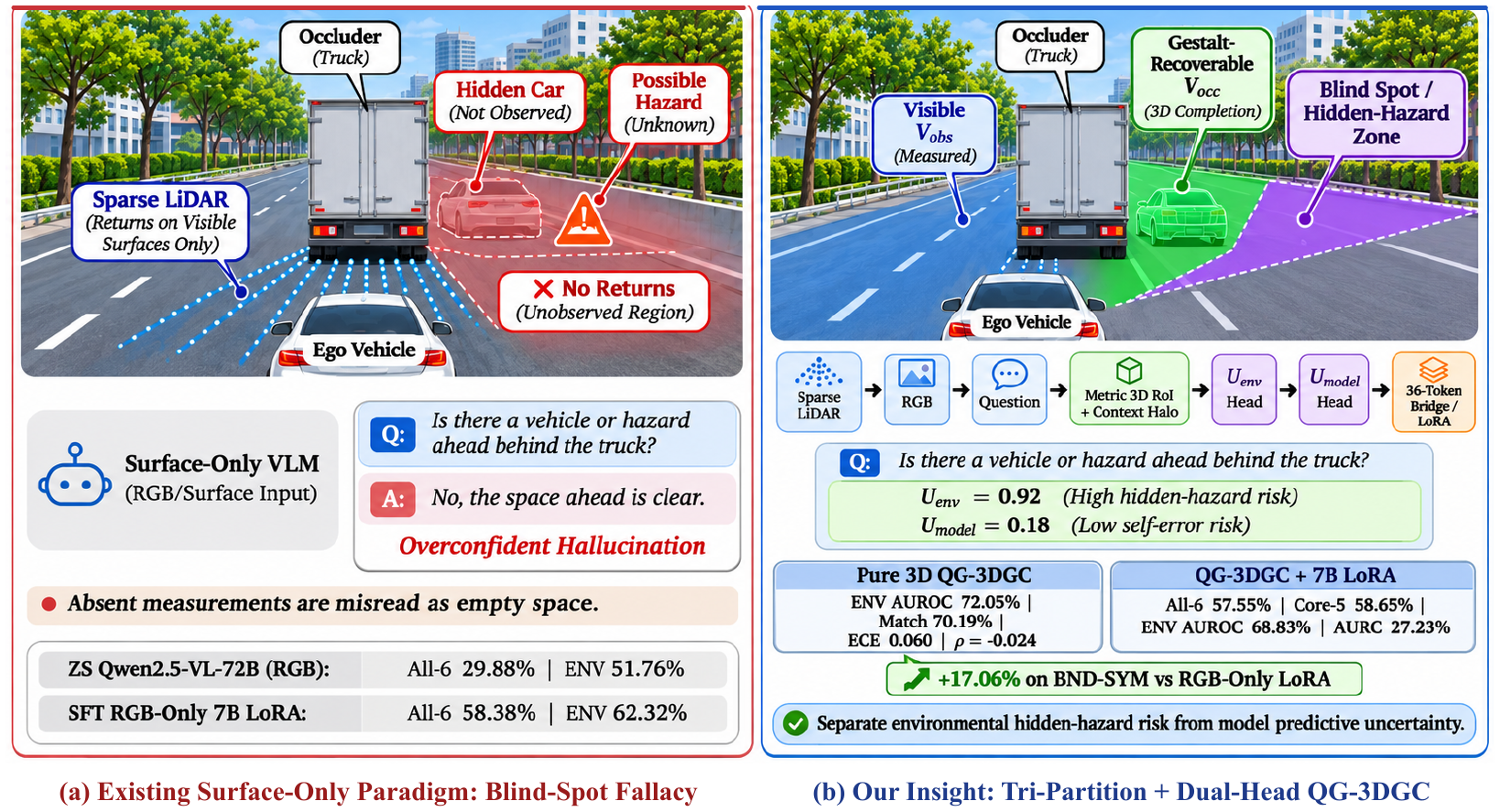}
    \captionof{figure}{Scientific Problem Diagnosis and Core Insight. \textbf{(a)} Surface-only VLMs equate absent returns with space, while prior tests suffer from geometric-rule and single-scalar confounders. \textbf{(b)} On \textsc{OccReason-Clean} ($N=4{,}716$), pure-3D \textsc{QG-3DGC} reaches \textbf{72.05\%} \texttt{ENV} AUROC ($\rho=-0.024$, AURC \textbf{30.5\%}) and 36-token LoRA reaches 68.83\% (57.55\% All-6, $\rho=+0.108$, AURC \textbf{27.2\%}), while RGB-Only LoRA leads All-6 (58.38\%, AURC 26.3\%).}
    \label{fig:teaser}
\end{figure*}

Conceptual analysis exposes three unverified epistemological premises in autonomous-driving visual question answering (AD-VQA). First, the \textbf{Visibility-Existence Equivalence Premise} treats absent 2D pixels or single-scan LiDAR returns as free space, whereas an empty ray behind an opaque truck is an \emph{absence of measurement}, not a measurement of absence (Figure~\ref{fig:teaser}a). Second, the \textbf{Occlusion Homogeneity Premise} conflates two physically distinct regimes: partially occluded curbs and vehicle flanks remain \emph{operationally recoverable} via 3D Gestalt completion ($\mathcal{V}_{\text{occ}}$), whereas deep ray-occluded shadow cones ($\mathcal{V}_{\text{shadow}}$) conceal dynamic traffic participants governed by flanking 3D road topology rather than deterministic range or ray-mask rules. Third, the \textbf{Single-Scalar Uncertainty Premise} collapses \emph{environmental blind-spot risk} ($U_{\text{env}}$) and \emph{model-internal predictive error} ($U_{\text{model}}$) into one confidence score, even though a model can be highly confident inside a hazardous blind spot or uncertain on visible surfaces. Indoor 3D-QA benchmarks rely on pre-reconstructed meshes without single-scan shadows \citep{azuma2022scanqa,ma2023sqa3d, a2gc}, while outdoor AD-VQA datasets lack dense 3D completion ground truth and confounder audits \citep{goyal2017vqav2,li2023pope}.

We formalize these premises into three falsifiable research questions:
\begin{itemize}[leftmargin=1.2em, itemsep=1.5pt, topsep=1.5pt]
  \item \textbf{RQ1 (Non-Rule Environmental Uncertainty):} \emph{Can a 3D-grounded model learn scene-conditional hidden-hazard risk $U_{\text{env}}$ inside ray-occluded zones strictly beyond task-subtype, ray-mask, and $(r, \phi)$ geometric rules?}
  \item \textbf{RQ2 (Zero-GT-Anchor Volumetric Grounding):} \emph{Once triangulation, numeric-spacing, and GT-derived anchors are removed, where does continuous 3D completion genuinely outperform zero-shot 72B VLMs and identically supervised RGB-Only LoRA?}
  \item \textbf{RQ3 (Native Dual-Uncertainty Dissociation):} \emph{Are $U_{\text{env}}$ and $U_{\text{model}}$ independently learnable in a single pass with distinct safety roles?}
\end{itemize}

\begin{table*}[t]
\centering
\caption{Conceptual Boundary Matrix Disentangling the Three Spatial Regimes of Occluded 3D Driving Reasoning. Each regime exhibits distinct sensor physics, operational recoverability, normative safety policy, and surface-only VLM failure mode.}
\label{tab:concept_boundaries}
\scriptsize
\setlength{\tabcolsep}{3.6pt}
\renewcommand{\arraystretch}{0.95}
\begin{tabularx}{\textwidth}{>{\raggedright\arraybackslash}p{2.35cm} >{\raggedright\arraybackslash}p{2.85cm} >{\raggedright\arraybackslash}p{2.85cm} >{\raggedright\arraybackslash}p{3.25cm} >{\raggedright\arraybackslash}X}
\toprule
\textbf{Spatial Regime} & \textbf{Physical Sensor Signature} & \textbf{Operational Recoverability} & \textbf{Normative Optimal Policy} & \textbf{Surface-Only VLM Failure Mode} \\
\midrule
\textbf{1. Directly Observable} ($\mathcal{V}_{\text{obs}}$) & High LiDAR density ($\rho_{\text{vis}}\ge 0.50$); $T(r)\approx 1$; unobstructed RGB. & Directly measurable from single-scan surface points. & Emit precise metric answer; low $U_{\text{env}}, U_{\text{model}}$. & Noisy metric distances under monocular RGB scale ambiguity (MAE $>2.1\text{\,m}$). \\
\textbf{2. Gestalt-Recoverable} ($\mathcal{V}_{\text{occ}}$) & Partial returns ($\rho_{\text{vis}}\ge 0.20$) on vehicle flanks or static road edges. & \emph{Recoverable} ($\text{Vol MAE}\le 3.5\text{\,m}^3$) via 3D shape/lane priors. & Complete occluded 3D geometry (volume, yaw, horizon); calibrate $U_{\text{model}}$. & Near-random collapse on occluded geometry; mistakes partial flank for whole object. \\
\textbf{3. Epistemic Blind Spot} ($\mathcal{V}_{\text{shadow}}$) & Zero returns ($V_{\text{obs}}=0$) behind opaque occluder ($O_{\text{ray}}=1, T\to 0$). & \emph{Irreducibly unobservable} for transient dynamic agents. & Estimate scene-conditional hazard $U_{\text{env}}$; never certify free space. & Unsafe dichotomy: certifies blind spots as safe (FSR 40\%) or over-abstains (FAR 80\%). \\
\bottomrule
\end{tabularx}
\end{table*}

To answer \textbf{RQ1--RQ2}, we construct \textbf{\textsc{OccReason-KITTI}} across all 4,649 SemanticKITTI semantic scene completion keyframes \citep{behley2019semantickitti}. After auditing a 36,134-QA diagnostic suite (\textsc{Diag}) that exposed option-triangulation, numeric-spacing, and coordinate-range shortcuts, we engineer \textbf{\textsc{OccReason-KITTI-Clean}} (25,765 QA pairs). Rather than leaking ground-truth boxes or unbalanced distractors, every object anchor originates strictly from single-scan visible clusters, continuous answers use shared train-quartile bins, and occluded hazard queries (\texttt{ENV}) balance opposite-label shadow zones 1:1 on $(r, |\phi|)$ where 10-feature geometric rules drop to 54.68\% AUROC.

To answer \textbf{RQ1--RQ3}, we propose native \textbf{Dual-Head \textsc{QG-3DGC}}, operating solely on single-scan LiDAR and front RGB at inference. Grounded in physical ray optics and corridor topology, it unifies query-guided 3D frustum completion with differentiable Beer-Lambert attenuation \citep{mildenhall2020nerf,sensoy2018evidential}, metric 3D context-halo pooling over completed flanking lanes, structurally decoupled heads for $U_{\text{env}}$ and stop-gradient $U_{\text{model}}$, and a 36-token continuous bridge into \texttt{Qwen2.5-VL-7B} LoRA \citep{bai2025qwen25vl,hu2022lora}.

Across two complementary main protocols---official Val~08 ($N=4{,}716$; Figure~\ref{fig:teaser}b) and a strictly zero-leakage unseen-sequence blind test (Seq~09+10, $N=3{,}781$, trained from scratch without prior checkpoints or sequence overlap)---we establish three core conclusions: (1) \textbf{RQ1:} volumetric 3D grounding learns scene-conditional blind-spot risk well beyond geometric rules (\textbf{72.05\%} Val / \textbf{73.02\%} Blind \texttt{ENV} AUROC) with consistent route-to-route stability and calibrated confidence; (2) \textbf{RQ2:} zero-shot VLMs stall near chance, and whereas \texttt{RGB-Only LoRA} relies on seen-route appearance (58.38\% Val $\to$ 51.23\% Blind), 3D grounding dominates metric horizon estimation and overtakes RGB-Only LoRA across unseen sequences; (3) \textbf{RQ3:} $U_{\text{env}}$ and $U_{\text{model}}$ exhibit near-orthogonal dissociation, enabling selective error rejection without conflating hidden-hazard risk.

\section{Related Work}
\label{sec:related}

\paragraph{3D Semantic Scene Completion (SSC).}
Volumetric scene completion from partial scans began with SSCNet \citep{song2017sscnet} and scaled to outdoor driving via SemanticKITTI \citep{behley2019semantickitti} atop KITTI \citep{geiger2012kitti}. Efficient LiDAR networks such as LMSCNet \citep{roldao2020lmscnet} and camera-based occupancy architectures---MonoScene \citep{cao2022monoscene}, VoxFormer \citep{li2023voxformer}, OccFormer \citep{zhang2023occformer}, Symphonies \citep{jiang2024symphonies}, and Occ3D \citep{tian2023occ3d} on nuScenes \citep{caesar2020nuscenes}---achieve strong dense voxel IoU over static geometry. However, standard SSC evaluates all occluded voxels uniformly as a dense reconstruction problem: it neither connects volumetric completion to natural-language spatial reasoning nor separates operationally recoverable geometry ($\mathcal{V}_{\text{occ}}$) from irreducible dynamic blind spots ($\mathcal{V}_{\text{shadow}}$), leaving the Occlusion Homogeneity Premise untested.

\begin{table*}[t]
\centering
\caption{Comparison of \textsc{OccReason-KITTI} (\textsc{Diag} \& \textsc{Clean}) with Driving and 3D-QA Benchmarks. \textsc{Clean} uniquely pairs dense 20-class 3D SSC and ray shadows with zero GT anchors, anti-shortcut gates, and 1:1 matched-$(r, |\phi|)$ non-rule hazard tests.}
\label{tab:benchmark_comp}
\scriptsize
\setlength{\tabcolsep}{3.5pt}
\resizebox{\textwidth}{!}{%
\begin{tabular}{lccccccc}
\toprule
\textbf{Benchmark} & \textbf{Domain} & \textbf{QA Pairs} & \textbf{Dense 3D SSC} & \textbf{Ray Shadow} & \textbf{Zero-GT Anchors} & \textbf{Anti-Rule} & \textbf{Dual-Unc.} \\
 & & & \textbf{Volumetric GT} & \textbf{Masks ($O_{\text{ray}}$)} & \textbf{\& Spacing Gate} & \textbf{Matched-$(r,\phi)$} & \textbf{($U_{\text{env}}\!\perp\!U_{\text{model}}$)} \\
\midrule
BDD-X \citep{kim2018bddx} / Talk2Car \citep{deruyttere2019talk2car} & Driving (2D) & 26K / 12K & -- & -- & -- & -- & -- \\
ScanQA \citep{azuma2022scanqa} / SQA3D \citep{ma2023sqa3d} & Indoor 3D & 41K / 33K & Mesh (Full) & -- & -- & -- & -- \\
NuScenes-QA \citep{qian2024nuscenesqa} / DriveLM \citep{sima2024drivelm} & Driving (3D) & 460K / 377K & 3D Boxes & -- & -- & -- & -- \\
LingoQA \citep{marcu2024lingoqa} / OmniDrive \citep{wang2025omnidrive} & Driving (Vid/3D) & 419K / 200K+ & Traj/Boxes & -- & -- & -- & -- \\
\midrule
\textsc{OccReason-KITTI-Diag} (Diagnostic Audit) & Driving (3D) & 36,134 & Yes (20-cls) & Yes (Polar) & Audited (\textsc{SC-5}) & Exposed ($90.8\%$ rule) & Post-hoc OOF \\
\rowcolor{RowHighlight}
\textbf{\textsc{OccReason-KITTI-Clean} (Main)} & \textbf{Driving (3D)} & \textbf{25,765} & \textbf{Yes (20-cls)} & \textbf{Yes (Polar)} & \textbf{Yes (100\% Gate)} & \textbf{Yes ($54.7\%$ rule)} & \textbf{Yes (Native)} \\
\bottomrule
\end{tabular}}
\end{table*}

\paragraph{Driving VLMs and 3D Spatial QA.}
Driving language benchmarks progressed from BDD-X \citep{kim2018bddx} and Talk2Car \citep{deruyttere2019talk2car} to multi-view VQA and end-to-end planners built on BLIP-2 \citep{li2023blip2}, LLaVA \citep{liu2023llava}, and Qwen2.5-VL \citep{bai2025qwen25vl}: NuScenes-QA \citep{qian2024nuscenesqa}, DriveLM \citep{sima2024drivelm}, LingoQA \citep{marcu2024lingoqa}, LMDrive \citep{shao2024lmdrive}, and OmniDrive \citep{wang2025omnidrive}. Parallel indoor 3D-QA datasets such as ScanQA \citep{azuma2022scanqa} and SQA3D \citep{ma2023sqa3d} motivated 3D-LLM \citep{hong20233dllm}, LLaVA-3D \citep{zhu2025llava3d}, and LiDAR-LLM \citep{yang2025lidarllm}. Yet outdoor AD-VQA datasets supervise only 2D pixels or 3D bounding boxes without ray-occlusion masks or volumetric completion ground truth (Table~\ref{tab:benchmark_comp}), while indoor 3D-LLMs operate on pre-reconstructed multi-view meshes that erase single-scan shadows altogether. Moreover, serializing 3D perception into text prompts discards dense clearance and ray-attenuation topology; we instead inject continuous 3D tokens via FiLM \citep{perez2018film}, Perceiver cross-attention \citep{jaegle2021perceiver}, and LoRA \citep{hu2022lora}.

\paragraph{Shortcut Auditing and Uncertainty Disentanglement.}
From VQA \citep{antol2015vqa}, VQAv2 \citep{goyal2017vqav2}, and GQA \citep{hudson2019gqa} to POPE \citep{li2023pope}, language and coordinate priors have repeatedly inflated multimodal scores without testing physical grounding. Meanwhile, uncertainty quantification separates aleatoric from epistemic variance \citep{kendall2017uncertainties} via selective prediction \citep{geifman2017selective}, Evidential Deep Learning \citep{sensoy2018evidential}, and LLM calibration \citep{kadavath2022know}, evaluated at scale with quantized vLLM inference \citep{kwon2023vllm,lin2024awq}. Yet driving VLMs still collapse external scene hazards and internal prediction errors into a single confidence scalar (or rely on deterministic ray masks). We close both gaps by enforcing matched-$(r, |\phi|)$ non-rule counterfactuals, coupling Beer-Lambert transmittance \citep{mildenhall2020nerf} with Metric 3D RoI context halos, and proving a native single-pass 2$\times$2 double-dissociation between $U_{\text{env}}$ and $U_{\text{model}}$.

\section{Formulation and \textsc{OccReason-KITTI-Clean}}
\label{sec:benchmark}

\subsection{Tri-Partition and Three Uncertainty Concepts}
\label{subsec:tripartition}

Over the standard SemanticKITTI forward ego volume $\Omega = [0, 51.2]\!\times\![-25.6, 25.6]\!\times\![-2.0, 4.4]\text{\,m}$ ($0.2\text{\,m}$ native voxels), each keyframe provides single-scan LiDAR occupancy $V_{\text{obs}}$, dense 20-class multi-sweep semantic completion $Y_{\text{ssc}}$, and a binary first-hit ray-occlusion mask $O_{\text{ray}}$. For any queried 3D region $Q \subset \Omega$, we measure how much true geometry is directly observed via the \emph{visibility ratio} $\rho_{\text{vis}}(Q) = |Q \cap V_{\text{obs}}| / \max(1, |Q \cap \text{Occ}(Y_{\text{ssc}})|)$ and how strongly upstream obstacles block LiDAR rays via the \emph{shadow ratio} $\rho_{\text{shd}}(Q) = |Q \cap O_{\text{ray}}| / |Q|$. Rather than treating occlusion as a uniform failure, these two physical observables induce a mutually exclusive and exhaustive tri-partition summarized in Table~\ref{tab:concept_boundaries}:
(1) \textbf{Directly Observable} ($\mathcal{V}_{\text{obs}}$: $\rho_{\text{vis}}\ge 0.50, \rho_{\text{shd}}<0.50$), where single-scan returns allow direct measurement;
(2) \textbf{Gestalt-Recoverable} ($\mathcal{V}_{\text{occ}}$: partial flanks with $\rho_{\text{vis}}\ge 0.20$ or continuous static road margins), where 3D structural priors reliably reconstruct occluded extent (marked empirically by a $2.3\times$ MAE phase transition at $\rho_{\text{vis}}=0.20$); and
(3) \textbf{Irreducible Epistemic Blind Spot} ($\mathcal{V}_{\text{shadow}}$: deep ray shadows with $O_{\text{ray}}=1$), where surface sensors alone cannot certify absent dynamic agents.

This tri-partition explains why trustworthy driving reasoning must separate \textbf{three distinct quantities} (Table~\ref{tab:concept_boundaries}): (i) \emph{deterministic geometric occlusion} ($O_{\text{ray}}, r, \phi$), governed directly by sensor ray-casting geometry; (ii) \emph{environmental hidden-hazard uncertainty} ($U_{\text{env}}$), capturing the scene-conditional likelihood that a ray-occluded zone conceals a dynamic participant given surrounding road and traffic context; and (iii) \emph{model predictive uncertainty} ($U_{\text{model}}$), estimating the probability that the model errs on a spatial query.

\subsection{From \textsc{Diag} Confounder Audit to \textsc{OccReason-Clean}}
\label{subsec:v4clean}

Before finalizing our benchmark, a systematic multi-probe audit of our initial 8-subtask suite (\textsc{OccReason-KITTI-Diag}, 36,134 queries) revealed three confounders that inflate naive scores without 3D grounding: (1) \emph{option triangulation} in shadow cones (\texttt{T2-SHD}), giving 100\% Options-Only accuracy; (2) \emph{asymmetric numeric distractor spacing} in metric distance queries (\texttt{T3-CLR}/\texttt{T4-BND}), enabling 83.8\%--98.2\% purely from numeric option gaps; and (3) \emph{range-azimuth rule leakage} in blind-spot classification (\texttt{T4-ABS}), where a coordinate-only GBDT scored 90.75\% AUROC as distant or off-axis zones are more occluded.

To eliminate these shortcuts by construction, we engineer \textbf{\textsc{OccReason-KITTI-Clean}} (21,049 train across Seq~\texttt{00}--\texttt{07}, \texttt{09}--\texttt{10}; 4,716 Val~08 queries across 815 keyframes; Table~\ref{tab:benchmark_comp}) around three principles:

\textbf{Zero-GT-Anchor Object Gestalt (\texttt{VIS-VOL}, \texttt{VIS-ORI}):} Every queried object coordinate $(r, \phi)$ is extracted exclusively from 3D connected components in the raw single-scan sweep $V_{\text{obs}}$, completely withholding ground-truth $Y_{\text{ssc}}$ during prompt generation before querying completed 3D volume and PCA orientation.

\textbf{Fixed-Quartile Corridor \& Horizon (\texttt{CLR-SYM}, \texttt{BND-SYM}, \texttt{COR}):} Shared train-quartile interval bins replace per-sample distractors, driving numeric-spacing probes down to chance (24.29\% on \texttt{BND-SYM}) alongside continuous meter regression. Auditing semantic option-value majority priors confirms low priors across \texttt{BND-SYM}, \texttt{COR}, \texttt{VIS-ORI}, and \texttt{VIS-VOL} (24.1\%--34.8\%), while identifying an 83.07\% tie-bin prior in clamped $0.8\text{\,m}$ clearances (\texttt{CLR-SYM}); we thus report \textbf{Core-4-NoTie} without \texttt{CLR-SYM}.

\begin{figure*}[t]
  \centering
  \includegraphics[width=1.0\textwidth]{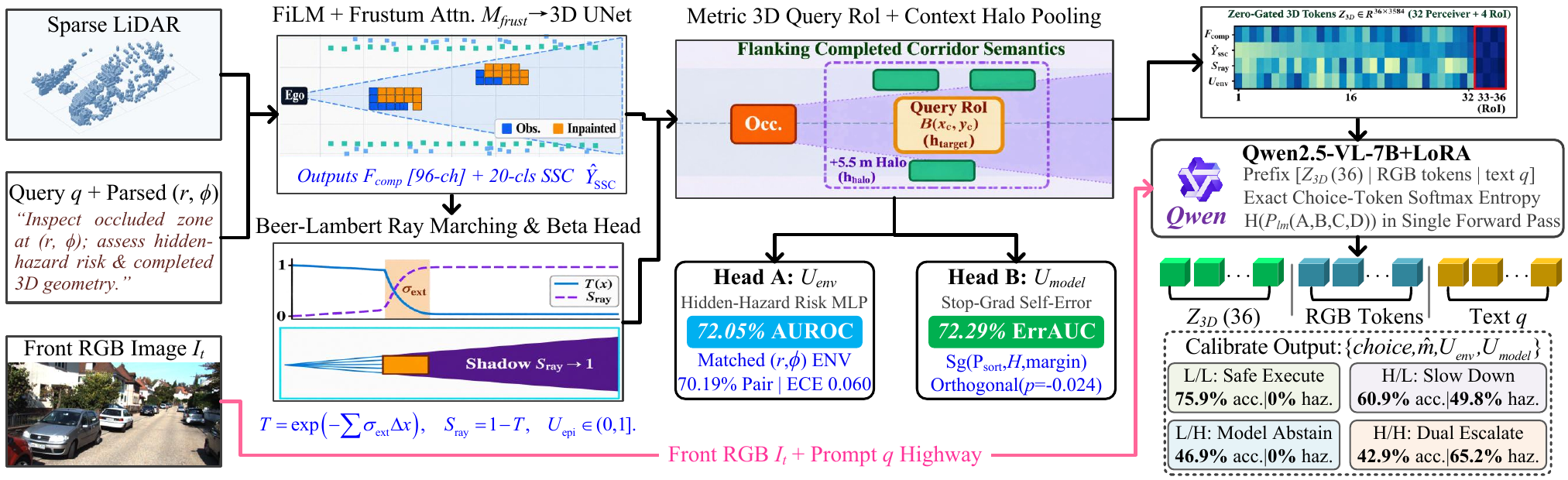}
  \caption{Architecture of Native Dual-Head \textsc{QG-3DGC} and 36-Token Multimodal LoRA Fusion. Operating strictly on single-scan LiDAR voxels $V_{\text{obs}}$, front RGB $I_t$, and query text $q$, Module~2 performs question-conditioned 3D Gestalt completion ($F_{\text{comp}}, \hat{Y}_{\text{ssc}}$) and differentiable paraxial Beer-Lambert attenuation ($S_{\text{ray}}$). Module~3 applies explicit \emph{Metric 3D Query RoI + Context Halo Pooling} feeding decoupled native heads for occluded-zone occupancy risk ($U_{\text{env}}$) and stop-gradient self-error ($U_{\text{model}}$). Module~4 injects 36 continuous 3D tokens (32 global Perceiver + 4 RoI-anchored) into \texttt{Qwen2.5-VL-7B} LoRA with exact single-pass choice-token softmax entropy; the bottom-right panel summarizes the unconfounded Pure-3D \texttt{ENV} ($n=682$) quadrant split (Table~\ref{tab:v4_dual_quad}).}
  \label{fig:architecture}
\end{figure*}

\textbf{Matched-$(r, |\phi|)$ Occluded-Zone Occupancy (\texttt{ENV}; $n_{\text{val}}=682$):} Candidate $4\!\times\!4\text{\,m}$ zones are restricted to heavily ray-occluded corridors ($\rho_{\text{shd}}\ge 0.70$, $\le 3$ hits) and balanced 1:1 across $(r, |\phi|)$ bins. Positives contain hidden motor-vehicle or VRU voxels in $Y_{\text{ssc}}$, whereas negatives contain valid static background/ground voxels explicitly excluding SemanticKITTI's invalid label~\texttt{255}. Under matched sampling, \texttt{Coord-Only}, \texttt{Ray-Mask}, and \texttt{Full-10} GBDTs stall near chance (47.24\%, 51.78\%, and 54.68\% AUROC), and all six text/option probes sit at 23.5\%--26.0\% (Figure~\ref{fig:v4_deep}a). Because multi-sweep SSC labels can retain moving-vehicle trails \citep{xia2023scpnet}, \texttt{ENV} evaluates \emph{multi-sweep occluded dynamic occupancy} under current shadows.

\section{Method: Native Dual-Head \textsc{QG-3DGC}}
\label{sec:method}

Figure~\ref{fig:architecture} illustrates \textbf{Dual-Head \textsc{QG-3DGC}}, built around three domain-grounded mechanisms directly mapped to \textbf{RQ1--RQ3}: (1) \emph{ray-coupled evidential vacuity}, integrating paraxial Beer-Lambert transmittance into Beta uncertainty to preserve occlusion monotonicity (\textbf{RQ2}); (2) \emph{target-vs.-context-halo 3D RoI pooling}, capturing completed corridor topology flanking empty shadow cones (\textbf{RQ1}); and (3) \emph{stop-gradient dual heads with a 36-token continuous bridge}, decoupling $U_{\text{env}}$ from $U_{\text{model}}$ without lossy text serialization (\textbf{RQ3}). Because Modules~2--4 consume any metric feature volume $\Phi$, it accepts LiDAR, camera occupancy \citep{li2023voxformer,zhang2023occformer}, or 4D radar.

\subsection{3D Frustum Gestalt Inpainter and Ray Physics}
\label{subsec:inpainter}

Given an 8-channel single-scan LiDAR tensor $V_{\text{obs}}$ (binary hit occupancy $V_{\text{obs}}^{(0)}\in\{0,1\}$ plus metric coordinates and local density), a 3D convolutional stem extracts initial geometry $F_0$. Rather than reconstructing the entire scene uniformly, the query text embedding $q$ modulates $F_0$ via bounded FiLM conditioning \citep{perez2018film} and gates spatial frustum attention $M_{\text{frust}}=\sigma(\langle F_{\text{mod}}, W_q q\rangle/\sqrt{C})$ along the queried direction (where $\sigma$ is the sigmoid, $\langle\cdot,\cdot\rangle$ is the channel inner product, $W_q$ is a learned projection, and $C$ is channel width). An anisotropic dilated 3D UNet then predicts completed volumetric features $F_{\text{comp}}$ and 20-class semantic logits $\hat{Y}_{\text{ssc}}$ preserving thin curb edges.

To represent sensor occlusion explicitly, predicted extinction density $\sigma_{\text{ext}}$ (combining learned completion density and observed LiDAR hits) drives FP32 differentiable \emph{paraxial} Beer-Lambert attenuation at fixed $(y, z)$ along ego depth $x$ \citep{mildenhall2020nerf} (exact on the forward axis $\phi=0^\circ$, providing a lightweight volumetric occlusion proxy):
\begin{equation}
\begin{aligned}
T(x,y,z) &= \exp\!\Bigl(-\sum_{x'<x} \sigma_{\text{ext}}(x',y,z)\,\Delta x\Bigr), \\
S_{\text{ray}} &= 1 - T,
\end{aligned}
\label{eq:ray}
\end{equation}
where $T(x,y,z)\in(0,1]$ denotes ray transmittance over upstream voxels $x'<x$, $\Delta x=0.4\text{\,m}$ is longitudinal voxel spacing, and $S_{\text{ray}}\in[0,1)$ is cumulative shadow probability. An Evidential Beta head conditioned on $[F_{\text{comp}}, S_{\text{ray}}, V_{\text{obs}}^{(0)}]$ outputs concentration parameters $(\alpha,\beta)$ yielding bounded epistemic vacuity $U_{\text{epi}}$ that increases monotonically as upstream extinction lowers $T$ behind occluders.

\begin{table*}[t]
\centering
\caption{Main Results on Strictly Deconfounded \textsc{OccReason-KITTI-Clean} (Val Seq~08, $N=4{,}716$, Zero GT Anchors, Zero Shortcuts). \textbf{Bold} denotes best non-post-hoc result per column; \underline{underline} second best (post-hoc OOF italicized). \texttt{Match-Pair} reports concordance across 9,343 matched-$(r, |\phi|)$ opposite-label pairs ($|\Delta r|\le 1.5\text{\,m}, |\Delta|\phi||\le 6^\circ$).}
\label{tab:v4_main}
\scriptsize
\setlength{\tabcolsep}{2.4pt}
\renewcommand{\arraystretch}{0.95}
\begin{tabular}{lccccccccccccc}
\toprule
\textbf{Model / Protocol} & \textbf{All-6} & \textbf{Core-5} & \textbf{VIS-} & \textbf{VIS-} & \textbf{CLR-} & \textbf{BND-} & \textbf{COR} & \textbf{ENV} & \textbf{ENV} & \textbf{Match-} & \textbf{ENV} & \textbf{$U_{\text{model}}$} & \textbf{AURC} \\
 & \textbf{(\%) $\uparrow$} & \textbf{(\%) $\uparrow$} & \textbf{VOL} & \textbf{ORI} & \textbf{SYM} & \textbf{SYM} & \textbf{Gnd} & \textbf{Acc} & \textbf{AUROC $\uparrow$} & \textbf{Pair $\uparrow$} & \textbf{ECE $\downarrow$} & \textbf{ErrAUC} & \textbf{(\%) $\downarrow$} \\
\midrule
\multicolumn{14}{l}{\textit{Deterministic Geometric Rules on \texttt{ENV} (Trained on 3,450 \texttt{ENV} Train Split)}} \\
Coord-Only GBDT ($r,\phi,|\phi|$) & \multicolumn{7}{c}{\multirow{3}{*}{\textit{\color{gray}ENV-only geometric-rule probes (not applicable to Core-5)}}} & -- & 47.24 & 49.02 & \multicolumn{3}{c}{\multirow{3}{*}{\textit{\color{gray}N/A}}} \\
Ray-Mask-Only GBDT & \multicolumn{7}{c}{} & -- & 51.78 & 52.22 & \multicolumn{3}{c}{} \\
Full-10-Feat Geom-Rule GBDT & \multicolumn{7}{c}{} & 45.45 & 54.68 & 51.92 & \multicolumn{3}{c}{} \\
\midrule
\multicolumn{14}{l}{\textit{Zero-Shot Foundation VLM Probes (\texttt{Qwen2.5-VL-7B} \& \texttt{72B-Instruct-AWQ})}} \\
ZS \texttt{Qwen2.5-VL-7B} (Text-Only) & 29.03 & 29.77 & 29.68 & 32.10 & 28.83 & 26.13 & 32.02 & 24.63 & 50.44 & 49.25 & 0.272 & 44.77 & 74.66 \\
ZS \texttt{Qwen2.5-VL-7B} (RGB-2D) & 24.85 & 25.83 & 31.68 & 33.41 & 18.40 & 22.21 & 23.68 & 19.06 & 47.21 & 47.81 & 0.363 & 46.44 & 77.22 \\
ZS \texttt{Qwen2.5-VL-72B-AWQ} (RGB) & 29.88 & 29.00 & 33.02 & 36.62 & 23.68 & 17.06 & 34.72 & 35.04 & 51.76 & 51.08 & 0.452 & 46.81 & 72.50 \\
\midrule
\multicolumn{14}{l}{\textit{Identically-Supervised Models on \textsc{OccReason-Clean} (Zero GT Leakage at Inference)}} \\
SFT \texttt{RGB-Only 7B LoRA} (Fair Base.) & \textbf{58.38} & \textbf{58.85} & \textbf{48.26} & \textbf{58.50} & \textbf{83.07} & 41.84 & \textbf{61.72} & \underline{55.57} & 62.32 & 59.39 & 0.277 & \underline{69.50} & \textbf{26.28} \\
\rowcolor{RowHighlight}
\textbf{Dual-Head \textsc{QG-3DGC} (Pure 3D, Ep5$^\dagger$)} & 51.89 & 50.59 & 38.50 & 38.17 & \textbf{83.07} & \textbf{58.90} & 33.74 & \textbf{59.53} & \textbf{72.05} & \textbf{70.19} & \textbf{0.060} & \textbf{72.29} & 30.50 \\
\rowcolor{RowLoRA}
\textbf{\textsc{QG-3DGC + 7B LoRA} (Ep1, 0.55/0.45)} & \underline{57.55} & \underline{58.65} & \underline{40.24} & \underline{56.60} & \textbf{83.07} & \underline{51.04} & \underline{60.86} & 51.03 & 68.83 & 65.00 & 0.130 & 67.92 & \underline{27.23} \\
\rowcolor{RowLoRA}
\quad $\hookrightarrow$ \textbf{3D RoI-Only + $H(p_{\text{LM}})$ (No-Tune, Rec.)} & \multicolumn{8}{c}{\textit{\color{gray}Same fixed Ep-1 LoRA checkpoint (zero Val-08 score tuning)}} & \underline{71.69} & \underline{68.95} & \underline{0.061} & 67.70 & 27.70 \\
\quad $\hookrightarrow$ Fixed 0.50/0.50 Blend (No-Tune) & \multicolumn{8}{c}{\textit{\color{gray}Same fixed Ep-1 LoRA checkpoint (equal unweighted blend)}} & 68.78 & 64.98 & 0.151 & 66.74 & 27.93 \\
\quad $\hookrightarrow$ 4-Fold Seg.\ Cross-Fit OOF (Post-Hoc) & \multicolumn{8}{c}{\textit{\color{gray}Same Ep-1 outputs; $w\!\in\![0.90,1.00]$ fit on other 3 segs}} & \textit{71.55} & \textit{68.54} & \textit{0.053} & -- & -- \\
\bottomrule
\multicolumn{14}{p{0.97\textwidth}}{\scriptsize $^\dagger$Stage~1 monitored Val~08 per epoch (Ep~5 monotonically highest = final epoch); Stage~2 ran 1 fixed epoch with preset 0.55/0.45 script weights. Recommended zero-tuning LoRA scoring pairs multimodal QA with internal 3D RoI-Only (71.69\% vs.\ 59.09\% verbalized) + pure $H(p_{\text{LM}})$.}
\end{tabular}
\end{table*}
\begin{figure*}[t]
  \centering
  \includegraphics[width=0.85\textwidth]{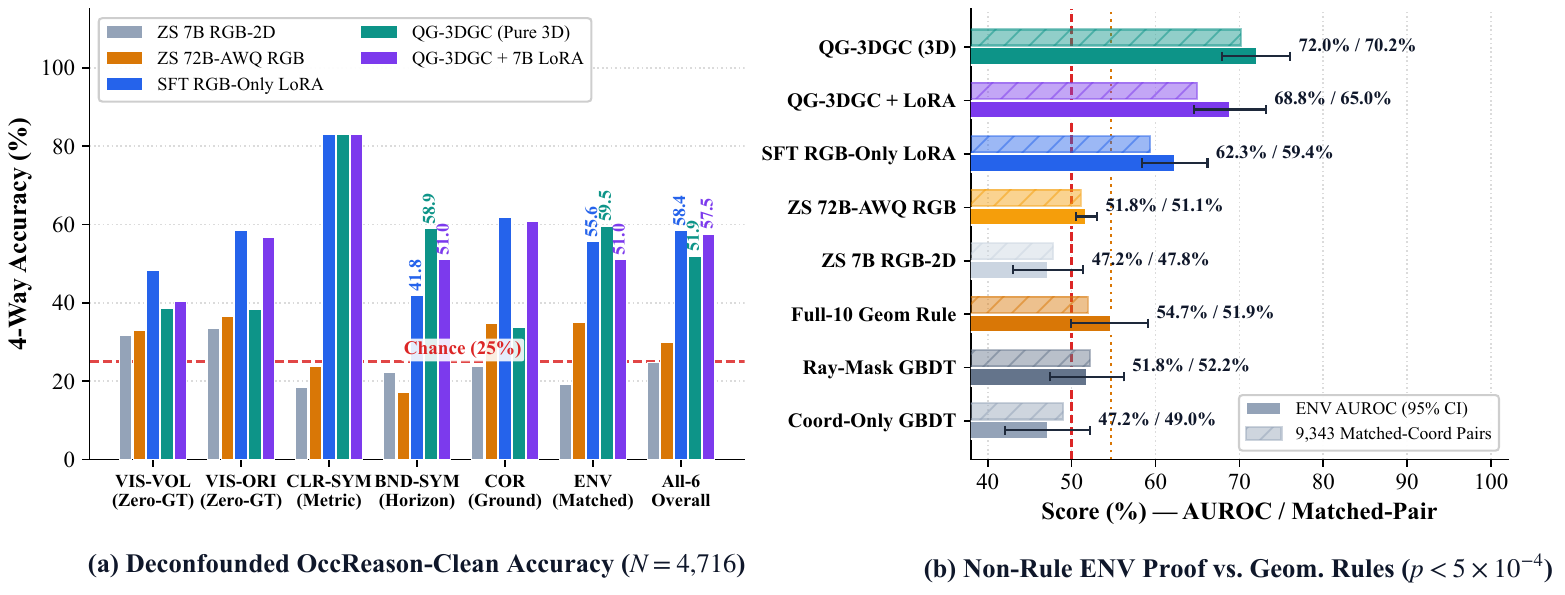}
  \caption{Multi-Method \textsc{OccReason-Clean} Accuracy and Non-Rule \texttt{ENV} Proof ($N=4{,}716$). \textbf{(a)} Zero-shot 7B/72B VLMs hover near 25\% chance; identically-supervised RGB-Only LoRA excels on visible-camera cues, whereas 3D volumetric grounding dominates metric horizon (\texttt{BND-SYM}: $+17.06\%$ 3D / $+9.20\%$ LoRA) and matched blind-spot risk (\texttt{ENV}). \textbf{(b)} Both \textsc{QG-3DGC} variants decisively surpass all deterministic geometric rules ($p<5\times 10^{-4}$) in AUROC (solid, 95\% CI) and 9,343 matched-pair concordance (hatched).}
  \label{fig:v4_main}
\end{figure*}
\subsection{Metric 3D Query RoI + Context Halo Pooling}
\label{subsec:roi_halo}
\begin{figure*}[t]
  \centering
  \includegraphics[width=0.88\textwidth]{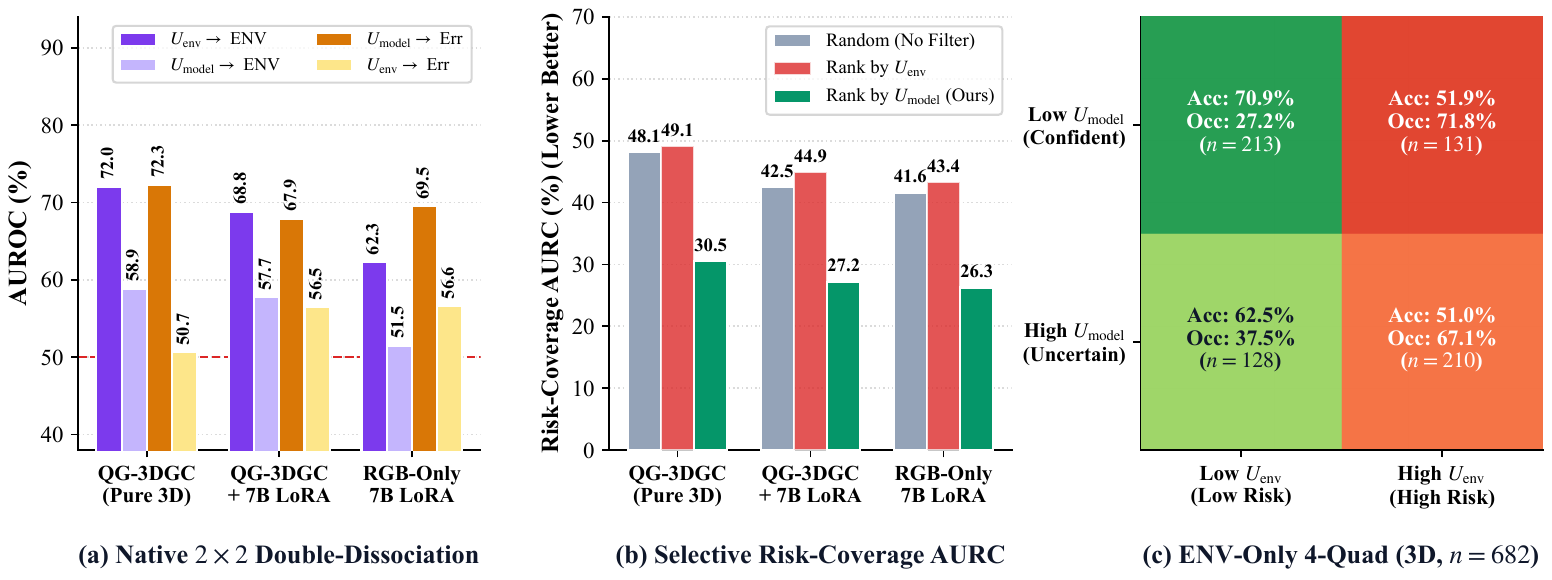}
  \caption{Dual-Uncertainty Dissociation and Unconfounded \texttt{ENV}-Only 4-Quadrant Split. \textbf{(a)} Cross-task ($N=4{,}716$): $U_{\text{env}}$ selectively predicts \texttt{ENV} occupancy (72.05\%) while $U_{\text{model}}$ predicts MCQ errors (72.29\%). \textbf{(b)} Ranking by $U_{\text{model}}$ cuts Risk-Coverage AURC by $15.2$--$17.6$ pts vs.\ random. \textbf{(c)} Strictly unconfounded \texttt{ENV}-only ($n=682$, Pure 3D) 4-quadrant split showing accuracy and hidden occupancy (zero \texttt{BND-SYM} mixing).}
  \label{fig:dual_unc}
\end{figure*}
Why can neural 3D reasoning outperform deterministic ray-casting rules when range and azimuth $(r, |\phi|)$ are matched? Because whether a ray-occluded cone hides an unseen vehicle or an empty facade depends on the \emph{completed 3D semantic corridor} surrounding the shadow—for example, continuous driving lanes and parked-vehicle rows versus building walls or hedges. Parsing $(r, \phi)$ purely from the query text (without GT access), we concatenate the completed physical volume $\Phi = [F_{\text{comp}}, \operatorname{softmax}(\hat{Y}_{\text{ssc}}), S_{\text{ray}}, V_{\text{obs}}^{(0)}]$ and apply differentiable \textbf{Metric 3D RoI + Context Halo Pooling}:
\begin{equation}
\begin{aligned}
  \mathbf{h}_{\text{target}} &= \operatorname{Pool}_{3D}\!\bigl(\Phi, \mathcal{B}(x_c, y_c, w)\bigr), \\
  \mathbf{h}_{\text{halo}} &= \operatorname{Pool}_{3D}\!\bigl(\Phi, \mathcal{B}(x_c, y_c, w + 5.5\text{\,m})\bigr),
\end{aligned}
  \label{eq:roi}
\end{equation}
where $\operatorname{Pool}_{3D}$ performs 3D box average pooling over the axis-aligned query region $\mathcal{B}(x_c, y_c, w)$ centered at $(x_c, y_c) = (r\cos\phi, r\sin\phi)$ with width $w = 4.0\text{\,m}$. Combining inner box features $\mathbf{h}_{\text{target}}$, outer $+5.5\text{\,m}$ corridor context $\mathbf{h}_{\text{halo}}$, and frustum-pooled global context $\mathbf{g}_{\text{global}}$ forms $\mathbf{z}_{\text{roi}} = [\mathbf{h}_{\text{target}}, \mathbf{h}_{\text{halo}}, \mathbf{g}_{\text{global}}]$, which drives option-contrastive MCQ logits $\hat{\boldsymbol{\ell}}_{\text{mcq}}$ and metric regression $\hat{m}$.

\subsection{Native Decoupled Dual Heads and 36-Token Bridge}
\label{subsec:dualhead}

To prevent external scene risk and internal prediction error from collapsing into one signal, we attach two structurally separated heads atop $\mathbf{z}_{\text{roi}}$:
(1) \textbf{Head~A (Environmental Risk $U_{\text{env}}$)} applies a sigmoid MLP $\hat{U}_{\text{env}} = \sigma(f_{\text{env}}(\mathbf{z}_{\text{roi}}))$ supervised on matched \texttt{ENV} occupancy labels to score whether the queried shadow conceals a hidden agent; and
(2) \textbf{Head~B (Stop-Gradient Model Uncertainty $U_{\text{model}}$)} reads detached predictive confidence statistics (sorted softmax probabilities, normalized entropy $H(\mathbf{p})/\log 4$, and top-2 margin) plus $\operatorname{sg}(\mathbf{f}_{\text{fused}})$ to predict live misclassification risk $\hat{U}_{\text{model}}$. Crucially, applying a stop-gradient barrier $\operatorname{sg}(\cdot)$ calibrates confidence without perturbing MCQ boundaries.

In Stage~2 multimodal fusion, a zero-gated bridge maps 32 global Perceiver tokens \citep{jaegle2021perceiver} and 4 RoI-anchored tokens into continuous embeddings $Z_{3D}$ prepended to \texttt{Qwen2.5-VL-7B}'s visual stream alongside native RGB tokens (rank-32 LoRA \citep{hu2022lora}). At inference, we also extract exact 4-way choice-token softmax entropy $H(p_{\text{LM}})/\log 4$. Stage~1 jointly optimizes:
\begin{equation}
\begin{aligned}
  \mathcal{L}_{\text{S1}} &= \mathcal{L}_{\text{MCQ}} + \lambda_{\text{env}}\mathcal{L}_{\text{env}} + \lambda_{\text{mod}}\mathcal{L}_{\text{mod}} \\
  &\quad + \lambda_{\text{SSC}}\mathcal{L}_{\text{SSC}} + \lambda_{\text{Ray}}\mathcal{L}_{\text{Ray}} + \lambda_{\text{Num}}\mathcal{L}_{\text{Num}},
\end{aligned}
  \label{eq:loss_v4}
\end{equation}
where $\mathcal{L}_{\text{MCQ}}$ is 4-way choice cross-entropy, $\mathcal{L}_{\text{env}}$ and $\mathcal{L}_{\text{mod}}$ are binary cross-entropy losses for Heads~A and~B, $\mathcal{L}_{\text{SSC}}$ is 20-class volumetric cross-entropy, $\mathcal{L}_{\text{Ray}}$ aligns $S_{\text{ray}}$ to $O_{\text{ray}}$, and $\mathcal{L}_{\text{Num}}$ is Smooth-$\ell_1$ regression on $\hat{m}$, combined with fixed non-negative task-balancing weights $\lambda_{\cdot}$. Stage~2 freezes the 3D backbone and minimizes autoregressive JSON cross-entropy $\mathcal{L}_{\text{LM}} + 0.35\,\mathcal{L}_{\text{env}}$.

\section{Experiments}
\label{sec:experiments}

\subsection{Dual-Protocol Setup and Controlled Fairness}
\label{subsec:setup}

We evaluate across two primary \textsc{OccReason-KITTI-Clean} protocols:
\textbf{(A) Official Val~08} ($N=4{,}716$, 815 keyframes; Table~\ref{tab:v4_main}, evaluated with 815-frame cluster bootstrap CIs and paired Wilcoxon tests), preserving standard SemanticKITTI comparability; and
\textbf{(B) Strictly Zero-Leakage Blind Test} (Seq~09+10, $N=3{,}781$, 560 keyframes; Main Table~\ref{tab:blind_test_09_10}), enforcing a disjoint 3-way split where cutoffs, geometric GBDTs, and 14,500 Stage~2 LoRA samples use only Train~00--07, Stage~1 trains \emph{strictly from scratch}, epoch selection, 4-quadrant medians, and calibration parameters freeze on Val~08, and inference runs once on unseen Seq~09+10 (plus Vehicle-vs.-VRU and natural-prevalence audits). Under both tracks, \texttt{RGB-Only 7B LoRA} shares identical task supervision, rank ($r=32$), schedule, and JSON schema without 3D inputs. We also report \textsc{Diag} surgical ablations ($N=6{,}514$, Table~\ref{tab:v3_ablations}).

\begin{table*}[t]
\centering
\caption{Cross-Task vs.\ Same-Sample \texttt{ENV} ($n=682$) Dual-Uncertainty Dissociation \& Unconfounded \texttt{ENV}-Only 4-Quadrant Split on \textsc{OccReason-KITTI-Clean}. \texttt{L/L}, \texttt{H/L}, \texttt{L/H}, \texttt{H/H} denote median splits of $(U_{\text{env}}, U_{\text{model}})$ strictly on \texttt{ENV} ($n=682$, zero \texttt{BND-SYM} mixing) showing Accuracy\% / Hidden-Occupancy\%.}
\label{tab:v4_dual_quad}

\scriptsize
\setlength{\tabcolsep}{2pt}
\renewcommand{\arraystretch}{0.95}

\begin{tabularx}{\textwidth}{
@{}
>{\raggedright\arraybackslash}p{0.15\textwidth}
*{8}{>{\centering\arraybackslash}X}
@{}
}
\toprule

\textbf{Supervised Model}
&
\shortstack{\textbf{$U_{\text{env}}\to$}\\\textbf{ENV}}
&
\shortstack{\textbf{$U_{\text{env}}\to$}\\\textbf{Err}}
&
\shortstack{\textbf{$U_{\text{mod}}\to$}\\\textbf{ENV}}
&
\shortstack{\textbf{$U_{\text{mod}}\to$}\\\textbf{Err}}
&
\shortstack{\textbf{AURC}\\\textbf{($\downarrow$)}}
&
\shortstack{\textbf{Spearman}\\\textbf{$\rho$ / \texttt{dCor}}}
&
\shortstack{\textbf{ENV L/L $\mid$ H/L}\\\textbf{Acc\% / Occ\%}}
&
\shortstack{\textbf{ENV L/H $\mid$ H/H}\\\textbf{Acc\% / Occ\%}}
\\

&
\textbf{AUROC (\%)}
&
\textbf{All-6 (\%)}
&
\textbf{AUROC (\%)}
&
\textbf{All-6 (\%)}
&
\textbf{Rnd / Env / Mod}
&
\textbf{All-6}
&
\textbf{($n=682$)}
&
\textbf{($n=682$)}
\\

\midrule

RGB-Only 7B LoRA
& 62.32
& 56.63
& 51.52
& 69.50
& \shortstack{41.62 / 43.35 /\\ \textbf{26.28}}
& $+0.436$ / $0.428$
& \shortstack{62.5/36.3 $\mid$\\61.9/74.3}
& \shortstack{53.0/45.6 $\mid$\\41.5/63.4}
\\

\rowcolor{RowHighlight}
\textbf{\shortstack[l]{Dual-Head\\\textsc{QG-3DGC}}}
& \textbf{72.05}
& 50.66
& 58.86
& \textbf{72.29}
& \shortstack{48.11 / 49.12 /\\30.50}
& \textbf{$-0.024$} / $0.267$
& \shortstack{\textbf{70.9}/27.2 $\mid$\\51.9/71.8}
& \shortstack{62.5/37.5 $\mid$\\51.0/67.1}
\\

\rowcolor{RowLoRA}
\textbf{\shortstack[l]{\textsc{QG-3DGC}\\+ 7B LoRA}}
& 68.83
& 56.50
& 57.74
& 67.92
& \shortstack{42.45 / 44.93 /\\27.23}
& $+0.108$ / \textbf{$0.199$}
& \shortstack{68.9/31.1 $\mid$\\42.8/67.6}
& \shortstack{52.4/46.9 $\mid$\\38.3/58.2}
\\

\bottomrule
\end{tabularx}
\end{table*}
\subsection{RQ1: Non-Rule Environmental Risk Across Val~08 and Blind Test~09+10}
\label{subsec:q1_res}

Tables~\ref{tab:v4_main}, \ref{tab:blind_test_09_10}, and Figure~\ref{fig:v4_main}b establish \textbf{RQ1}. Once coordinate and ray-mask priors are balanced on \texttt{ENV}, deterministic rules and zero-shot VLMs perform poorly on Val~08 (54.68\% \texttt{Full-10} AUROC) and remain brittle under route shift on unseen Blind Test~09+10: \texttt{Full-10} reaches 75.71\% AUROC on Seq~09 yet collapses to 55.30\% on Seq~10 (64.98\% pooled), while \texttt{RGB-Only LoRA} drops from 65.55\% to 50.46\% (59.81\% pooled, ECE 0.302).

In contrast, \textbf{Dual-Head \textsc{QG-3DGC} (Pure 3D)} learns transferable flanking-corridor topology: on Val~08 it achieves \textbf{72.05\%} \texttt{ENV} AUROC ($+17.37\%$ over Full-10 rules, $p<5\times 10^{-4}$; $4.6\times$ lower ECE than RGB-Only LoRA), and when trained \emph{from scratch} on 00--07 it reaches \textbf{73.02\%} on unseen Seq~09+10 ($+8.04\%$ over Full-10 rules, $p<10^{-4}$; \textbf{70.76\%} 1:1 bipartite concordance), staying consistent across both Seq~09 (\textbf{74.25\%}) and Seq~10 (\textbf{72.69\%}). Furthermore, dissecting Stage~2 \textsc{QG-3DGC + 7B LoRA} on Val~08 shows that verbalized LLM risk degrades calibration, whereas extracting the internal \textbf{3D RoI-Only} head yields \textbf{71.69\%} AUROC (ECE \textbf{0.061}, confirmed under 4-fold cross-fitting). Freezing this exact \textbf{3D RoI-Only + $H(p_{\text{LM}})$} rule transfers cleanly to Blind Test~09+10: it raises \texttt{ENV} AUROC over the preset 0.55/0.45 blend (64.69\% $\to$ \textbf{67.41\%}; 69.05\% Seq~09 / 65.48\% Seq~10) and cuts neural ECE to \textbf{0.093} (lowest among neural models).

\begin{table*}[t]
\centering
\caption{\textbf{Main Blind-Test Results: Strictly Zero-Leakage Evaluation on Unseen SemanticKITTI Seq~09+10} ($N=3{,}781$ queries, 560 keyframes; Train~00--07, Val~08 selection/calibration, single-pass frozen eval; Stage~1 trained \emph{strictly from scratch}). \textbf{Motor / VRU AUC} separates hidden motor vehicles ($n=389$) from vulnerable road users ($n=24$); \textbf{NatPrev ECE} reports Val-08-calibrated natural-prevalence ECE ($N=5{,}741$).}
\label{tab:blind_test_09_10}
\scriptsize
\setlength{\tabcolsep}{2.2pt}
\resizebox{\textwidth}{!}{%
\begin{tabular}{lccccccccccc}
\toprule
\textbf{Model / Protocol (Train~00--07 $\to$ Test~09+10)} & \textbf{All-6} & \textbf{Core-5} & \textbf{BND-SYM} & \textbf{ENV} & \textbf{Seq~09 / 10} & \textbf{1:1 Bip.} & \textbf{ENV} & \textbf{$U_{\text{mod}}$} & \textbf{AURC} & \textbf{Motor / VRU} & \textbf{NatPrev} \\
 & \textbf{(\%)} & \textbf{(\%)} & \textbf{Acc (MAE)} & \textbf{AUROC} & \textbf{ENV AUC} & \textbf{Match} & \textbf{ECE $\downarrow$} & \textbf{ErrAUC} & \textbf{(\%) $\downarrow$} & \textbf{AUROC (\%)} & \textbf{ECE (Cal) $\downarrow$} \\
\midrule
Coord-Only GBDT & -- & -- & -- & 60.30 & 59.96 / 60.83 & 58.97 & 0.030 & -- & -- & -- & -- \\
Ray-Mask-Only GBDT & -- & -- & -- & 46.62 & 54.62 / 39.87 & 45.45 & 0.107 & -- & -- & -- & -- \\
Full-10 Geom-Rule GBDT & -- & -- & -- & 64.98 & \textbf{75.71} / 55.30 & 65.72 & 0.070 & -- & -- & 65.5 / 56.6 & \textbf{0.078} \\
\midrule
ZS \texttt{Qwen2.5-VL-7B} (RGB-2D) & 29.94 & 30.83 & 26.25 (6.05) & 50.85 & 49.57 / 51.24 & 50.37 & 0.358 & 48.75 & 71.02 & 51.0 / 49.1 & -- \\
SFT \texttt{RGB-Only 7B LoRA} & 51.23 & 50.22 & 38.21 (5.12) & 59.81 & 65.55 / 50.46 & 60.20 & 0.302 & 65.05 & 35.92 & 60.1 / 55.3 & 0.082 \\
\rowcolor{RowHighlight}
\textbf{Dual-Head \textsc{QG-3DGC} (Pure 3D, Scratch)} & \textbf{54.77} & 52.22 & \textbf{64.46 (3.03)} & \textbf{73.02} & 74.25 / \textbf{72.69} & \textbf{70.76} & 0.104 & \textbf{69.02} & \textbf{29.94} & \textbf{73.2 / 70.0} & 0.091 \\
\textsc{QG-3DGC + 7B LoRA} (Preset 0.55/0.45) & 54.14 & \textbf{54.96} & 50.54 (4.62) & 64.69 & 70.30 / 57.73 & 63.64 & 0.152 & 66.65 & 31.11 & 64.9 / 61.4 & -- \\
\rowcolor{RowLoRA}
\textbf{\textsc{QG-3DGC + 7B LoRA} (3D RoI + $H_{\text{LM}}$, Rec.)} & 54.14 & \textbf{54.96} & 50.54 (4.62) & 67.41 & 69.05 / 65.48 & 65.36 & \textbf{0.093} & 66.51 & 31.62 & 67.3 / 68.6 & 0.087 \\
\bottomrule
\end{tabular}}
\end{table*}
\begin{table*}[t]
\centering
\caption{\textsc{OccReason-Diag} Scaling and Surgical Ablations ($N=6{,}514$ Full-8 / Core-7 $N=5{,}699$ / SC-5 $N=4{,}069$; 29,620 train; 815-frame Wilcoxon $p$ vs.\ Full \textsc{QG-3DGC}).}
\label{tab:v3_ablations}
\scriptsize
\setlength{\tabcolsep}{4.0pt}
\renewcommand{\arraystretch}{0.85}
\begin{tabular}{lcccccccccc}
\toprule
\textbf{Model / Ablation (\textsc{Diag})} & \textbf{Full-8} & \textbf{Core-7} & \textbf{SC-5} & \textbf{T1} & \textbf{T3} & \textbf{T4} & \textbf{Dist MAE} & \textbf{Epi F1} & \textbf{Obs.\ FSR /} & \textbf{Wilcoxon} \\
 & \textbf{(\%)$\uparrow$} & \textbf{(\%)$\uparrow$} & \textbf{(\%)$\uparrow$} & \textbf{Gest.} & \textbf{Corr.} & \textbf{Epist.} & \textbf{(m)$\downarrow$} & \textbf{(\%)$\uparrow$} & \textbf{BSHR (\%)$\downarrow$} & \textbf{$p$ (Core-7)} \\
\midrule
ZS \texttt{Qwen72B} Sparse LiDAR & 48.60 & 41.94 & 32.27 & 25.43 & 32.15 & 72.09 & 0.47 & 38.27 & 40.0 / 0.34 & $<10^{-72}$ \\
ZS \texttt{Qwen72B} + 3D Text Prompt & 38.79 & 36.57 & 32.76 & 32.82 & 35.77 & 46.50 & 1.70 & 90.36 & 4.0 / 9.03 & $<10^{-87}$ \\
\rowcolor{RowLoRA}
\textsc{QG-3DGC + Qwen7B LoRA} & \textbf{65.12} & \textbf{60.13} & 47.90 & 50.49 & \textbf{70.18} & \textbf{75.46} & \textbf{0.45} & \textbf{94.33} & \textbf{0.0} / 4.42 & $0.030$ \\
\midrule
\rowcolor{RowHighlight}
\textbf{Full \textsc{QG-3DGC} (Pure 3D)} & 63.56 & 58.34 & \textbf{49.89} & \textbf{69.09} & 63.07 & 57.06 & 1.57 & 89.77 & \textbf{0.0} / 1.77 & -- \\
\quad w/o 3D Gestalt (LiDAR+QA Only) & 60.33 & 54.66 & 45.76 & 63.79 & 57.12 & 56.87 & 1.78 & 88.65 & 0.0 / 1.52 & $6.3\!\times\!10^{-12}$ \\
\quad w/o Frustum RoI Attn & 62.25 & 56.90 & 48.78 & 67.73 & 60.55 & 56.01 & 1.76 & 89.37 & 0.0 / 1.86 & $1.4\!\times\!10^{-3}$ \\
\quad w/o Ray-Shadow Loss & 62.76 & 57.43 & 49.10 & 65.33 & 62.15 & 56.69 & 1.66 & 88.96 & 0.0 / 1.23 & $8.2\!\times\!10^{-2}$ \\
\quad w/o Epistemic Beta Head & 60.10 & 54.43 & 46.67 & 66.81 & 57.73 & 54.97 & 1.70 & \textcolor{red}{\textbf{0.00}} & \textcolor{red}{\textbf{70.4}} / \textcolor{red}{\textbf{15.26}} & $1.5\!\times\!10^{-11}$ \\
\bottomrule
\end{tabular}
\end{table*}
\begin{figure*}[t]
  \centering
  \includegraphics[width=0.88\textwidth]{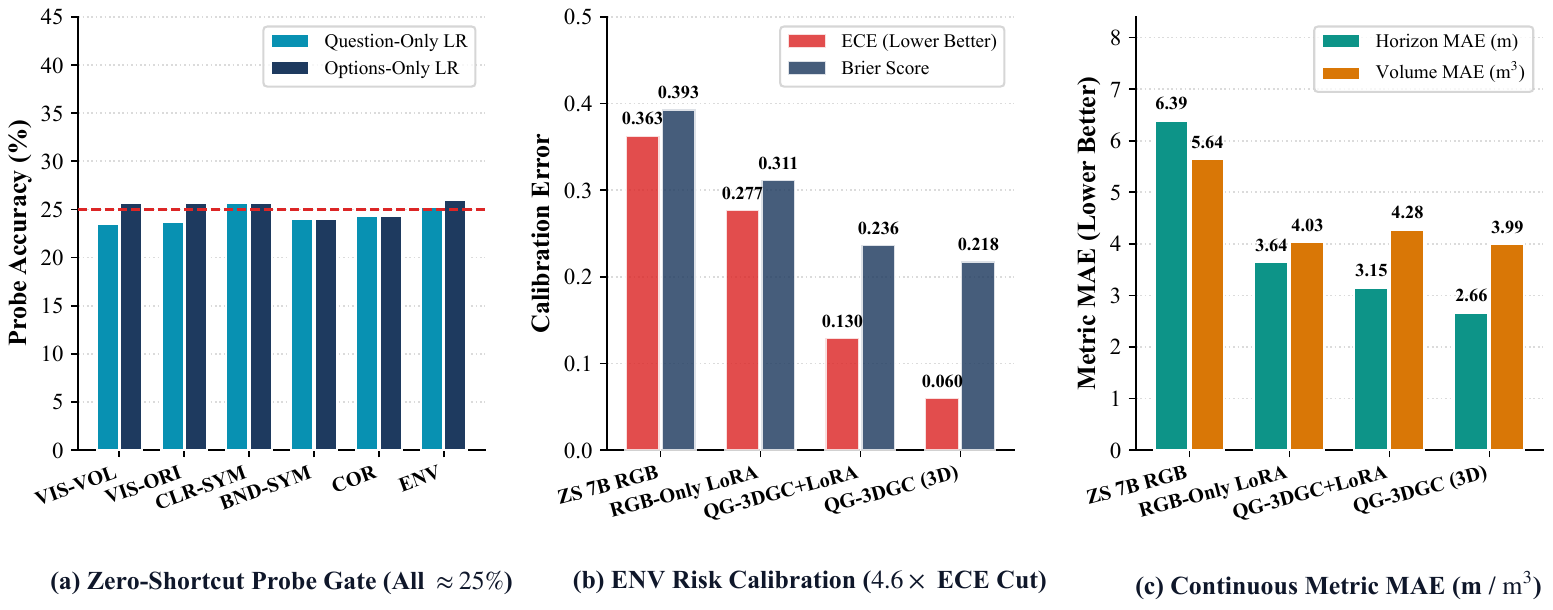}
  \caption{\textsc{OccReason-KITTI-Clean} Anti-Shortcut Verification, Risk Calibration, and Metric MAE ($N=4{,}716$). \textbf{(a)} All six subtasks pass Question/Options-Only LR gates at 23.5\%--26.0\% chance. \textbf{(b)} Pure-3D cuts \texttt{ENV} ECE $4.6\times$ below \texttt{RGB-Only LoRA} ($0.060$ vs.\ $0.277$). \textbf{(c)} Horizon (\texttt{BND-SYM}) and volume (\texttt{VIS-VOL}) MAE.}
  \label{fig:v4_deep}
\end{figure*}
\subsection{RQ2: Zero-GT Grounding and Unseen-Route Modality Reversal}
\label{subsec:q2_res}

Tables~\ref{tab:v4_main}, \ref{tab:blind_test_09_10}, and Figure~\ref{fig:v4_main}a expose a striking generalization contrast between seen-layout Val~08 and completely unseen Seq~09+10. Across both splits, zero-shot scaling (7B $\to$ 72B) stalls near chance (24.85\%--29.94\%). Under matched 14.5K supervision on Val~08, \texttt{RGB-Only LoRA} leads visible appearance queries (58.38\% All-6), whereas pure-3D dominates occluded horizon (\textbf{58.90\%} \texttt{BND-SYM}, $+17.06\%$ over RGB, \textbf{2.66\,m} MAE) and \textsc{QG-3DGC + 7B LoRA} matches RGB on Core-5 ($p=0.271$) while keeping 3D gains.

Crucially, on unseen Blind Test~09+10 (Table~\ref{tab:blind_test_09_10}), this ranking \textbf{reverses in favor of 3D grounding}: \texttt{RGB-Only LoRA} suffers substantial domain drop (58.38\% $\to$ 51.23\% All-6; 38.21\% \texttt{BND-SYM}, 5.12\,m MAE), whereas from-scratch pure-3D climbs to \textbf{54.77\%} All-6 and \textbf{64.46\%} \texttt{BND-SYM} (\textbf{3.03\,m} MAE), and \textsc{QG-3DGC + 7B LoRA} wins \textbf{Core-5 (54.96\%)} and Core-4-NoTie (\textbf{55.11\%}), significantly outperforming \texttt{RGB-Only LoRA} overall ($54.14\%$ vs.\ $51.23\%$, 560-frame Wilcoxon $p=6.4\times 10^{-7}$). Volumetric 3D topology thus transfers robustly across novel road geometries where monocular RGB cues overfit.

\subsection{RQ3: Dual-Uncertainty Dissociation and Frozen Quadrant Transfer}
\label{subsec:q3_res}

Figure~\ref{fig:dual_unc}, Table~\ref{tab:v4_dual_quad}, and Table~\ref{tab:blind_test_09_10} confirm \textbf{RQ3} on both Val~08 and Blind Test~09+10. Cross-task on Val~08 ($N=4{,}716$; Figure~\ref{fig:dual_unc}a--b), $(U_{\text{env}}, U_{\text{model}})$ exhibits a clean double dissociation: $U_{\text{env}}$ isolates hidden \texttt{ENV} occupancy without ranking general errors, whereas $U_{\text{model}}$ predicts All-6 errors and lowers selective risk (AURC drops by 15.2--17.6 points vs.\ random). On Blind Test~09+10, pure-3D attains \textbf{69.02\%} $U_{\text{model}}$ ErrAUROC (\textbf{29.94\%} AURC), while 3D-RoI LoRA retains low non-linear coupling ($\rho=+0.179$, \texttt{dCor} $0.204$, 66.51\% ErrAUROC) alongside near-zero Val~08 dependence (\texttt{NMI} $0.046$, \texttt{dCor} $0.199$ vs.\ $0.428$ for \texttt{RGB-Only}). Moreover, freezing Val~08 medians without re-tuning stratifies unseen \texttt{ENV} occupancy across four quadrants (22.1\% vs.\ 72.8\% for pure 3D).

\subsection{Safety Audits (VRU \& Natural Prevalence) and Ablations}
\label{subsec:ablations}

Figure~\ref{fig:v4_deep} verifies near-chance text/option gates (23.5\%--26.0\%), $4.6\times$ calibration error reduction, and metric MAE gains. On \textsc{Diag} ablations (Table~\ref{tab:v3_ablations}; same-\textsc{Clean} ablations remain future work), text-serialized 3D prompts (\texttt{72B + 3D Text}) trail continuous LoRA tokens ($-23.56\%$ Core-7, $p<10^{-87}$), removing 3D Gestalt or frustum attention degrades spatial accuracy, and ablating the Beta head collapses Epistemic F1 to 0\% while spiking observable False-Safe Rate to \textbf{70.36\%}.

Evaluating deployment-critical edge cases inside Blind Test~09+10 (Table~\ref{tab:blind_test_09_10}), 3D representations preserve sensitivity to small-footprint hidden \textbf{vulnerable road users (VRUs)}: pure-3D achieves \textbf{70.0\%} and 3D-RoI LoRA \textbf{68.6\%} VRU AUROC (37.5\% Recall@20\%FPR), whereas \texttt{Full-10 GBDT} drops to 56.6\% and \texttt{RGB-Only LoRA} stalls at 55.3\%. Under unbalanced natural-prevalence \texttt{ENV} evaluation ($5{,}741$ occluded candidates, 13.74\% positive), applying Val-08-frozen prior-shift and temperature calibration slashes ECE to \textbf{0.091} (3D, 72.89\% AUROC) and \textbf{0.087} (LoRA).

\section{Conclusion}
\label{sec:conclusion}

We diagnosed three foundational flaws in autonomous-driving spatial VQA, equating absent sensor returns with free space, evaluating occluded reasoning under shortcut-confounded labels, and collapsing scene hazard ($U_{\text{env}}$) with model predictive error ($U_{\text{model}}$), and addressed them via \textsc{OccReason-KITTI-Clean} and Dual-Head \textsc{QG-3DGC}. Across official Val~08 and a strictly zero-leakage unseen-sequence blind test (Seq~09+10, Stage~1 from scratch), experiments establish a clear cross-route advantage: while \texttt{RGB-Only LoRA} relies on seen-route appearance, volumetric 3D grounding dominates occluded horizon accuracy, non-rule blind-spot detection (\textbf{72.05\%} Val / \textbf{73.02\%} Blind AUROC), VRU sensitivity, and unseen-route overall accuracy via our 36-token bridge (\textbf{54.96\%} Core-5, \textbf{0.093} ECE), with near-orthogonal dual uncertainties.


\bibliography{references}

@inproceedings{geiger2012kitti,
  title     = {Are We Ready for Autonomous Driving? The {KITTI} Vision Benchmark Suite},
  author    = {Geiger, Andreas and Lenz, Philip and Urtasun, Raquel},
  booktitle = {Proceedings of the IEEE/CVF Conference on Computer Vision and Pattern Recognition (CVPR)},
  pages     = {3354--3361},
  year      = {2012}
}

@inproceedings{behley2019semantickitti,
  title     = {{SemanticKITTI}: A Dataset for Semantic Scene Understanding of {LiDAR} Sequences},
  author    = {Behley, Jens and Garbade, Martin and Milioto, Andres and Quenzel, Jan and Behnke, Sven and Stachniss, Cyrill and Gall, Jurgen},
  booktitle = {Proceedings of the IEEE/CVF International Conference on Computer Vision (ICCV)},
  pages     = {9297--9307},
  year      = {2019}
}

@inproceedings{caesar2020nuscenes,
  title     = {{nuScenes}: A Multimodal Dataset for Autonomous Driving},
  author    = {Caesar, Holger and Bankiti, Varun and Lang, Alex H. and Vora, Sourabh and Liong, Venice Erin and Xu, Qiang and Krishnan, Anush and Pan, Yu and Baldan, Giancarlo and Beijbom, Oscar},
  booktitle = {Proceedings of the IEEE/CVF Conference on Computer Vision and Pattern Recognition (CVPR)},
  pages     = {11621--11631},
  year      = {2020}
}

@inproceedings{song2017sscnet,
  title     = {Semantic Scene Completion from a Single Depth Image},
  author    = {Song, Shuran and Yu, Fisher and Zeng, Andy and Chang, Angel X. and Savva, Manolis and Funkhouser, Thomas},
  booktitle = {Proceedings of the IEEE/CVF Conference on Computer Vision and Pattern Recognition (CVPR)},
  pages     = {1746--1754},
  year      = {2017}
}

@inproceedings{roldao2020lmscnet,
  title     = {{LMSCNet}: Lightweight Multiscale 3D Semantic Completion},
  author    = {Roldao, Luis and de Charette, Raoul and Verroust-Blondet, Anne},
  booktitle = {International Conference on 3D Vision (3DV)},
  pages     = {111--119},
  year      = {2020}
}

@inproceedings{cao2022monoscene,
  title     = {{MonoScene}: Monocular 3D Semantic Scene Completion},
  author    = {Cao, Anh-Quan and de Charette, Raoul},
  booktitle = {Proceedings of the IEEE/CVF Conference on Computer Vision and Pattern Recognition (CVPR)},
  pages     = {3991--4001},
  year      = {2022}
}

@inproceedings{li2023voxformer,
  title     = {{VoxFormer}: Sparse Voxel Transformer for Camera-Based 3D Semantic Scene Completion},
  author    = {Li, Yiming and Yu, Zhiding and Choy, Christopher and Xiao, Chaowei and Alvarez, Jose M. and Fidler, Sanja and Feng, Chen and Anandkumar, Anima},
  booktitle = {Proceedings of the IEEE/CVF Conference on Computer Vision and Pattern Recognition (CVPR)},
  pages     = {9087--9098},
  year      = {2023}
}

@inproceedings{zhang2023occformer,
  title     = {{OccFormer}: Dual-Path Transformer for Vision-Based 3D Semantic Occupancy Prediction},
  author    = {Zhang, Yunpeng and Zhu, Zheng and Du, Dalong},
  booktitle = {Proceedings of the IEEE/CVF International Conference on Computer Vision (ICCV)},
  pages     = {9433--9443},
  year      = {2023}
}

@inproceedings{tian2023occ3d,
  title     = {{Occ3D}: A Large-Scale 3D Occupancy Prediction Benchmark for Autonomous Driving},
  author    = {Tian, Xiaoyu and Jiang, Tao and Yun, Longfei and Mao, Yucheng and Yang, Huitong and Wang, Yue and Wang, Yue and Zhao, Hang},
  booktitle = {Advances in Neural Information Processing Systems (NeurIPS)},
  volume    = {36},
  year      = {2023}
}

@inproceedings{jiang2024symphonies,
  title     = {Symphonize 3D Semantic Scene Completion with Contextual Instance Queries},
  author    = {Jiang, Haoyi and Cheng, Tianheng and Gao, Naiyu and Zhang, Haoyang and Lin, Tianwei and Liu, Wenyu and Wang, Xinggang},
  booktitle = {Proceedings of the IEEE/CVF Conference on Computer Vision and Pattern Recognition (CVPR)},
  pages     = {20258--20267},
  year      = {2024}
}

@inproceedings{qian2024nuscenesqa,
  title     = {{NuScenes-QA}: A Multi-Modal Visual Question Answering Benchmark for Autonomous Driving Scenario},
  author    = {Qian, Tianwen and Chen, Jingjing and Zhuo, Linhai and Jiao, Yang and Jiang, Yu-Gang},
  booktitle = {Proceedings of the AAAI Conference on Artificial Intelligence (AAAI)},
  volume    = {38},
  pages     = {4542--4550},
  year      = {2024}
}

@inproceedings{sima2024drivelm,
  title     = {{DriveLM}: Driving with Graph Visual Question Answering},
  author    = {Sima, Chonghao and Renz, Katrin and Chitta, Kashyap and Chen, Li and Zhang, Hanxue and Xie, Chengen and Beißwenger, Jens and Luo, Ping and Geiger, Andreas and Li, Hongyang},
  booktitle = {European Conference on Computer Vision (ECCV)},
  pages     = {256--274},
  year      = {2024}
}

@inproceedings{marcu2024lingoqa,
  title     = {{LingoQA}: Visual Question Answering for Autonomous Driving},
  author    = {Marcu, Ana-Maria and Chen, Long and H{\"u}nermann, Jan and Karnsund, Alice and Hanotte, Benoit and Chidananda, Prajwal and Nair, Saurabh and Badrinarayanan, Vijay and Kendall, Alex and Shotton, Jamie and Arani, Elahe and Sinavski, Oleg},
  booktitle = {European Conference on Computer Vision (ECCV)},
  pages     = {252--269},
  year      = {2024}
}

@inproceedings{wang2025omnidrive,
  title     = {{OmniDrive}: A Holistic Vision-Language Dataset for Autonomous Driving with Counterfactual Reasoning},
  author    = {Wang, Shihao and Yu, Zhiding and Jiang, Xiaohui and Lan, Shiyi and Shi, Min and Chang, Nadine and Kautz, Jan and Li, Ying and Alvarez, Jose M.},
  booktitle = {Proceedings of the IEEE/CVF Conference on Computer Vision and Pattern Recognition (CVPR)},
  year      = {2025}
}

@inproceedings{shao2024lmdrive,
  title     = {{LMDrive}: Closed-Loop End-to-End Driving with Large Language Models},
  author    = {Shao, Hao and Hu, Yuxuan and Wang, Letian and Song, Guanglu and Waslander, Steven L. and Liu, Yu and Li, Hongsheng},
  booktitle = {Proceedings of the IEEE/CVF Conference on Computer Vision and Pattern Recognition (CVPR)},
  pages     = {15120--15130},
  year      = {2024}
}

@inproceedings{deruyttere2019talk2car,
  title     = {{Talk2Car}: Taking Control of Your Self-Driving Car},
  author    = {Deruyttere, Thierry and Vandenhende, Simon and Grujicic, Dusan and Van Gool, Luc and Moens, Marie-Francine},
  booktitle = {Proceedings of the Conference on Empirical Methods in Natural Language Processing (EMNLP)},
  pages     = {2088--2098},
  year      = {2019}
}

@inproceedings{kim2018bddx,
  title     = {Textual Explanations for Self-Driving Vehicles},
  author    = {Kim, Jinkyu and Rohrbach, Anna and Darrell, Trevor and Canny, John and Akata, Zeynep},
  booktitle = {European Conference on Computer Vision (ECCV)},
  pages     = {563--578},
  year      = {2018}
}

@inproceedings{yang2025lidarllm,
  title     = {{LiDAR-LLM}: Exploring the Potential of Large Language Models for 3D {LiDAR} Understanding},
  author    = {Yang, Senqiao and Liu, Jiaming and Zhang, Ray and Pan, Mingjie and Guo, Zoey and Li, Xiaoqi and Chen, Zehui and Gao, Peng and Guo, Yandong and Zhang, Shanghang},
  booktitle = {Proceedings of the AAAI Conference on Artificial Intelligence (AAAI)},
  year      = {2025}
}

@inproceedings{hong20233dllm,
  title     = {{3D-LLM}: Injecting the 3D World into Large Language Models},
  author    = {Hong, Yining and Zhen, Haoyu and Chen, Peihao and Zheng, Shuhong and Du, Yilun and Chen, Zhenfang and Gan, Chuang},
  booktitle = {Advances in Neural Information Processing Systems (NeurIPS)},
  volume    = {36},
  year      = {2023}
}

@inproceedings{azuma2022scanqa,
  title     = {{ScanQA}: 3D Question Answering for Spatial Scene Understanding},
  author    = {Azuma, Daichi and Miyanishi, Taiki and Kurita, Shuhei and Kawanabe, Motoaki},
  booktitle = {Proceedings of the IEEE/CVF Conference on Computer Vision and Pattern Recognition (CVPR)},
  pages     = {19129--19139},
  year      = {2022}
}

@inproceedings{ma2023sqa3d,
  title     = {{SQA3D}: Situated Question Answering in 3D Scenes},
  author    = {Ma, Xiaojian and Yong, Silong and Zheng, Zilong and Li, Qing and Liang, Yitao and Zhu, Song-Chun and Huang, Siyuan},
  booktitle = {International Conference on Learning Representations (ICLR)},
  year      = {2023}
}

@inproceedings{zhu2025llava3d,
  title     = {{LLaVA-3D}: A Simple Yet Effective Pathway to Empowering {LMMs} with 3D-Awareness},
  author    = {Zhu, Chenming and Wang, Tai and Zhang, Wenwei and Pang, Jiangmiao and Liu, Xihui},
  booktitle = {Proceedings of the IEEE/CVF International Conference on Computer Vision (ICCV)},
  year      = {2025}
}

@article{bai2025qwen25vl,
  title   = {Qwen2.5-{VL} Technical Report},
  author  = {Bai, Shuai and Chen, Keqin and Liu, Xuejing and Wang, Jialin and Ge, Wenbin and Song, Sibo and Dang, Kai and Wang, Peng and Wang, Shijie and Tang, Jun and others},
  journal = {arXiv preprint arXiv:2502.13923},
  year    = {2025}
}

@inproceedings{liu2023llava,
  title     = {Visual Instruction Tuning},
  author    = {Liu, Haotian and Li, Chunyuan and Wu, Qingyang and Lee, Yong Jae},
  booktitle = {Advances in Neural Information Processing Systems (NeurIPS)},
  volume    = {36},
  year      = {2023}
}

@inproceedings{li2023blip2,
  title     = {{BLIP-2}: Bootstrapping Language-Image Pre-training with Frozen Image Encoders and Large Language Models},
  author    = {Li, Junnan and Li, Dongxu and Savarese, Silvio and Hoi, Steven},
  booktitle = {International Conference on Machine Learning (ICML)},
  pages     = {19730--19742},
  year      = {2023}
}

@inproceedings{antol2015vqa,
  title     = {{VQA}: Visual Question Answering},
  author    = {Antol, Stanislaw and Agrawal, Aishwarya and Lu, Jiasen and Mitchell, Margaret and Batra, Dhruv and Zitnick, C. Lawrence and Parikh, Devi},
  booktitle = {Proceedings of the IEEE International Conference on Computer Vision (ICCV)},
  pages     = {2425--2433},
  year      = {2015}
}

@inproceedings{goyal2017vqav2,
  title     = {Making the {V} in {VQA} Matter: Elevating the Role of Image Understanding in Visual Question Answering},
  author    = {Goyal, Yash and Khot, Tejas and Summers-Stay, Douglas and Batra, Dhruv and Parikh, Devi},
  booktitle = {Proceedings of the IEEE Conference on Computer Vision and Pattern Recognition (CVPR)},
  pages     = {6904--6913},
  year      = {2017}
}

@inproceedings{hudson2019gqa,
  title     = {{GQA}: A New Dataset for Real-World Visual Reasoning and Compositional Question Answering},
  author    = {Hudson, Drew A. and Manning, Christopher D.},
  booktitle = {Proceedings of the IEEE/CVF Conference on Computer Vision and Pattern Recognition (CVPR)},
  pages     = {6700--6709},
  year      = {2019}
}

@inproceedings{li2023pope,
  title     = {Evaluating Object Hallucination in Large Vision-Language Models},
  author    = {Li, Yifan and Du, Yifan and Zhou, Kun and Wang, Jinpeng and Zhao, Wayne Xin and Wen, Ji-Rong},
  booktitle = {Proceedings of the Conference on Empirical Methods in Natural Language Processing (EMNLP)},
  pages     = {292--305},
  year      = {2023}
}

@inproceedings{sensoy2018evidential,
  title     = {Evidential Deep Learning to Quantify Classification Uncertainty},
  author    = {Sensoy, Murat and Kaplan, Lance and Kandemir, Melih},
  booktitle = {Advances in Neural Information Processing Systems (NeurIPS)},
  volume    = {31},
  year      = {2018}
}

@inproceedings{kendall2017uncertainties,
  title     = {What Uncertainties Do We Need in {Bayesian} Deep Learning for Computer Vision?},
  author    = {Kendall, Alex and Gal, Yarin},
  booktitle = {Advances in Neural Information Processing Systems (NeurIPS)},
  volume    = {30},
  year      = {2017}
}

@inproceedings{geifman2017selective,
  title     = {Selective Classification for Deep Neural Networks},
  author    = {Geifman, Yonatan and El-Yaniv, Ran},
  booktitle = {Advances in Neural Information Processing Systems (NeurIPS)},
  volume    = {30},
  year      = {2017}
}

@inproceedings{mildenhall2020nerf,
  title     = {{NeRF}: Representing Scenes as Neural Radiance Fields for View Synthesis},
  author    = {Mildenhall, Ben and Srinivasan, Pratul P. and Tancik, Matthew and Barron, Jonathan T. and Ramamoorthi, Ravi and Ng, Ren},
  booktitle = {European Conference on Computer Vision (ECCV)},
  pages     = {405--421},
  year      = {2020}
}

@inproceedings{perez2018film,
  title     = {{FiLM}: Visual Reasoning with a General Conditioning Layer},
  author    = {Perez, Ethan and Strub, Florian and de Vries, Harm and Dumoulin, Vincent and Courville, Aaron},
  booktitle = {Proceedings of the AAAI Conference on Artificial Intelligence (AAAI)},
  volume    = {32},
  year      = {2018}
}

@inproceedings{jaegle2021perceiver,
  title     = {Perceiver: General Perception with Iterative Attention},
  author    = {Jaegle, Andrew and Gimeno, Felix and Brock, Andy and Vinyals, Oriol and Zisserman, Andrew and Carreira, Joao},
  booktitle = {International Conference on Machine Learning (ICML)},
  pages     = {4651--4664},
  year      = {2021}
}

@inproceedings{hu2022lora,
  title     = {{LoRA}: Low-Rank Adaptation of Large Language Models},
  author    = {Hu, Edward J. and Shen, Yelong and Wallis, Phillip and Allen-Zhu, Zeyuan and Li, Yuanzhi and Wang, Shean and Wang, Lu and Chen, Weizhu},
  booktitle = {International Conference on Learning Representations (ICLR)},
  year      = {2022}
}

@inproceedings{lin2024awq,
  title     = {{AWQ}: Activation-aware Weight Quantization for On-Device {LLM} Compression and Acceleration},
  author    = {Lin, Ji and Tang, Jiaming and Tang, Haotian and Yang, Shang and Chen, Wei-Ming and Wang, Wei-Chen and Xiao, Guangxuan and Dang, Xingyu and Gan, Chuang and Han, Song},
  booktitle = {Proceedings of Machine Learning and Systems (MLSys)},
  year      = {2024}
}

@inproceedings{kwon2023vllm,
  title     = {Efficient Memory Management for Large Language Model Serving with {PagedAttention}},
  author    = {Kwon, Woosuk and Li, Zhuohan and Zhuang, Siyuan and Sheng, Ying and Zheng, Lianmin and Yu, Cody Hao and Gonzalez, Joseph E. and Zhang, Hao and Stoica, Ion},
  booktitle = {Proceedings of the ACM SIGOPS Symposium on Operating Systems Principles (SOSP)},
  pages     = {611--626},
  year      = {2023}
}

@article{kadavath2022know,
  title   = {Language Models (Mostly) Know What They Know},
  author  = {Kadavath, Saurav and Conerly, Tom and Askell, Amanda and Henighan, Tom and Drain, Dawn and Perez, Ethan and Schiefer, Nicholas and Hatfield-Dodds, Zac and DasSarma, Nova and Tran-Johnson, Eli and others},
  journal = {arXiv preprint arXiv:2207.05221},
  year    = {2022}
}

@inproceedings{xia2023scpnet,
  title     = {{SCPNet}: Semantic Scene Completion on Point Cloud},
  author    = {Xia, Zhaoyang and Liu, Youquan and Li, Xin and Zhu, Xinge and Ma, Yuexin and Li, Yikang and Hou, Yuenan and Qiao, Yu},
  booktitle = {Proceedings of the IEEE/CVF Conference on Computer Vision and Pattern Recognition (CVPR)},
  pages     = {17642--17651},
  year      = {2023}
}

@inproceedings{a2gc,
  author    = {Li, Zhenyu and Shang, Tianyi},
  title     = {{A2GC}: Asymmetric Aggregation with Geometric Constraints for Locally Aggregated Descriptors},
  booktitle = {Proceedings of the IEEE/CVF Conference on Computer Vision and Pattern Recognition (CVPR)},
  year      = {2026},
  pages     = {19423--19431},
}

@article{li2025place,
  title={Place recognition meet multiple modalities: a comprehensive review, current challenges and future development},
  author={Li, Zhenyu and Shang, Tianyi and Xu, Pengjie and Deng, Zhaojun},
  journal={Artificial Intelligence Review},
  volume={58},
  number={11},
  pages={363},
  year={2025},
  publisher={Springer}
}
\bibliographystyle{icml2027}


\end{document}